# Policy-Governed Progressive Autonomy for Vision Agents

Edward C. Cheng[1] and Shem Cheng[2]

[1] Deliberative Democracy Lab, Stanford University, Stanford, California, U.S.A.
echeng04@stanford.edu
[2] Oracle Corporation, Redwood Shores, California, U.S.A.
shem.cheng@oracle.com

**Abstract.** A vision model’s confidence does not establish whether its proposed actions should execute without human review. We study a governance lifecycle that uses prospective human-validated evidence to qualify an action class, requires approval to grant authority, checks each proposal, and withdraws authority when human-reviewed probes indicate deteriorating reliability. The 5% false-certification bound applies to one evaluation of the threshold sequence for one action class. Repeated evaluations have no stream-wide correction. Three preregistered experiments used a single untuned PatchCore configuration on MVTec LOCO AD and a perfect, instantaneous simulated reviewer. Two formative experiments examined stage-based qualification and informed the per-action mechanism. Experiment 2’s primary matched-coverage comparison was inconclusive. Under a controlled reliability shift in Experiment 3, revocation reduced wrong autonomous releases from 206 to 128 (38%) relative to a static twin with the same initial authorization, threshold, and probe schedule. Post-change error among autonomous releases was 22.8% with revocation and 22.9% with the twin, both above the 10% budget. No revocations occurred in the ten eligible stationary runs. The results quantify the exposure that revocation can avert and the risk that remains during detection.

## 1 Introduction

When a vision agent acts on a prediction, a perception error can have operational consequences. Vision-language-action systems such as PaLM-E, RT-2, and OpenVLA couple perception to action [12, 17, 26]. Their ability to interpret a scene leaves a separate policy question: under what evidence may a proposed action execute without human review?

Prior work describes principles for accountable agents [8, 9] and an architecture that places human-in-the-loop (HITL) oversight outside the agent [7]. We used Inquiryon’s Autonomous Multi-agent Platform (AMP) as the independent governance layer. AMP applies policy, routes decisions to human review, and manages authority over the agent’s proposed actions. AMP is listed as a resource by the Safe AI Agents Initiative at Stanford’s Deliberative Democracy Lab.

We study this separation in industrial visual inspection, where releasing a defective part and rejecting a good part have different consequences. We used fixed PatchCore scores [20] on MVTec LOCO AD [5] and simulated review from ground truth to isolate the governance mechanism.

We ask three research questions:

- **RQ1.** Does learned decision reliability translate into autonomous authority under stage-based qualification?
- **RQ2.** Are qualification of an autonomous operating state and authorization of an individual action separable, and is a confidence threshold sufficient to make granted authority selective?
- **RQ3.** When the reliability of an authorized action class degrades, is that authority withdrawn in time to limit wrong autonomous actions, without being withdrawn when reliability is stable?

Experiments 1 and 2 examined stage-based qualification on frozen perception records. Their formative results informed the action-specific mechanism, which Experiment 3 tested prospectively under a controlled reliability shift.

The paper makes two contributions:

- An operational lifecycle for reversible autonomy. The Learn–Qualify–Authorize–Monitor–Requalify lifecycle combines established selective-risk methods with action-specific eligibility, administrative approval, per-proposal policy checks, and probe-triggered revocation. The 5% false-certification bound applies to one evaluation per action class (Sections 3.1–3.5).
- A controlled evaluation of authority withdrawal. The preregistered study uses a static twin to isolate the effects of revocation on wrong autonomous releases, residual release error, and human review (Sections 3.5 and 4.5).

# 2 Related Work

## 2.1 Visual Anomaly Detection and Vision-Capable Agents

MVTec AD [6] established a standard benchmark for unsupervised industrial anomaly detection, and MVTec LOCO AD [5] added logical anomalies, violations of constraints on the count, position or combination of otherwise normal parts. PatchCore [20] compares patch features with a memory bank of nominal features and performs strongly without anomalous training data but, like other local-feature methods, is weaker on logical anomalies [5]. MVTec AD 2 [16] adds changed acquisition conditions, a natural next benchmark for autonomy under real distribution change.

Recent work has coupled visual inspection with reasoning, action logging, and human feedback [4]. We hold perception fixed and study how a separate governance layer grants and withdraws authority.

### 2.2 Human-in-the-Loop, Selective Prediction, and Learning to Defer

HITL methods are widely used in computer vision to improve training data, manage uncertainty, provide assurance and support operational review [21, 23]. Selective prediction addresses when a model should abstain. Geifman and El-Yaniv [14] certify a confidence threshold whose risk on the accepted cases is bounded with high probability, and SelectiveNet [15] learns prediction and rejection jointly to improve the risk–coverage trade-off. Distribution-free risk control generalizes such guarantees to calibrating the threshold of an arbitrary predictor, including through fixed-sequence multiple testing [2, 3]. Learning-to-defer methods learn whether an automated predictor or a human expert should decide each case [18, 19], and related work optimizes human–machine complementarity rather than model accuracy alone [24, 25].

We adopt the accepted-slice risk guarantee from selective classification [14] and the fixed-sequence threshold search from Learn then Test [2], using exact one-sided Clopper–Pearson bounds [10] (Section 3.5). AMP applies these methods to prospective, human-reviewed evidence within an action class. Qualification makes that class eligible for administrative approval. After approval, each proposal must still meet the class threshold and policy, and human-reviewed probes can trigger withdrawal. This lifecycle integration is the contribution. Static selective prediction on detector confidence is an empirical baseline (Eq. 7).

### 2.3 Adjustable and Adaptive Autonomy

Adjustable autonomy studies how control moves dynamically between automated systems and humans. Scerri et al. [22] formalize transfer-of-control strategies for adjustable autonomy, and work on sliding autonomy in human–robot teams allocates control dynamically as tasks and conditions evolve [11]. Abraham et al. [1] connect adaptive autonomy to vision-based robotics, arguing that a loss of vision-model reliability should reduce autonomy and increase human involvement.

AMP operationalizes adjustable autonomy as a permission tied to an action class and policy version. The probe monitor can withdraw permission while leaving the detector and its predictions fixed, complementing drift-detection approaches that use new evidence to adapt a model [13].

## 3 Policy-Governed Progressive Autonomy for Vision Agents

### 3.1 Separation of Perception and Decision Authority

In the inspection testbed, the vision model provides its proposed disposition and perception signals. AMP estimates the reliability of that proposal from validated operational evidence and policy context. It then chooses whether to execute the proposal, require human review, or use a policy-defined fallback.

Perception confidence measures how strongly the model favors its proposal. Decision reliability estimates how often comparable proposals are validated as correct. Autonomous authority determines, by policy, whether the agent may execute the proposal without review.

## 3.2 Learn, Qualify, Authorize, Monitor, and Requalify

The proposed operational model consists of five phases. Learn collects human decisions and operational outcomes so that the governance layer can estimate whether agent proposals are reliable. Qualify determines whether there is sufficient prospective evidence for an action class to become eligible for controlled autonomy. Authorize applies the qualified authority to each individual proposal. Monitor continues to sample and validate autonomous decisions. Requalify requires fresh evidence when reliability deteriorates, the decision model changes, or authority policy changes.

AMP can automatically tighten authority by revoking it or routing an action to human review. Loosening authority requires new evidence and human approval.

## 3.3 Action-Specific Authority and Risk-Constrained Qualification

Authority is scoped by action class rather than treated as a single property of the agent. For each class c, policy defines an autonomous-risk budget, an execution threshold, an evidence requirement, and a fallback. Qualification is based on the subset of prospective human-labelled decisions that would have been authorized at a candidate threshold. If the one-sided upper confidence bound on the error rate of that authorized slice is within the class risk budget and the minimum evidence requirement is met, the class may be presented for human approval. This selective-risk criterion prevents uniformly high but non-discriminative approval scores from qualifying merely because they authorize many decisions.

An individual proposal executes autonomously only when the class has current approval, the learned approval probability meets its threshold, and the proposal passes the remaining policy checks and is not selected for probing. Otherwise AMP routes the proposal to human review or the class-specific fallback.

A policy-controlled fraction of eligible decisions is routed to human review as probes. Probe outcomes and verified downstream failures provide evidence about the current autonomous slice. Evidence of deterioration can warn the operator or revoke the affected action class. Revocation returns that class to qualification with fresh evidence, while unaffected classes can retain their own authority. This makes autonomous authority conditional on continuing operational evidence rather than historical performance alone.

## 3.4 Dataset and Vision Model

We use MVTec LOCO AD [5], which contains five industrial inspection categories (breakfast box, juice bottle, pushpins, screw bag and splicing connectors). Its training and validation splits contain only normal images (1,778 and 305 images); anomalies occur only in the test split. The test split contains 1,568 images: 575 good, 432 with *structural* anomalies (local defects such as dents, scratches or contamination) and 561 with *logical* anomalies (violations of constraints on the count, position or combination of otherwise normal parts). Image-level ground truth is taken from the test folder; pixel masks are not used. The complete test split is the evaluation data. Its anomaly prevalence (993/1,568 = 63.3%) is a property of the benchmark rather than an assumed production defect rate, and all autonomy and error rates below should be read with this prevalence in mind. Anomaly type is analysis-only metadata and is never visible to the governance layer.

PatchCore [20] is the fixed perception model, with the anomalib 2.6.2 default configuration and no tuning (WideResNet-50-2 backbone pretrained on ImageNet, layer2 and layer3 features, coreset ratio 0.1, nine nearest neighbours, 256×256 resize); one model per category is fitted on normal training images only and outputs an image-level anomaly score $s_i$. The library’s default post-processing fits a threshold on labelled data, so we disabled it and kept raw scores. Scores were computed once and frozen, and the perception model never receives human feedback.

Because the validation split contains only normal images, we set the operating point using a quantile of normal validation scores. For category $c$ with validation-normal scores $V_c$ (54–69 images per category), with mean $\mu_c$ and standard deviation $\sigma_c$, we set

$$\tau_c = Q_{0.95}(V_c) \tag{1}$$

and derive, for every test image $i$ of category $c$, the proposal and two perception signals

$$a_i = \begin{cases} \text{defective, if } s_i \geq \tau_c \\ \text{good, otherwise} \end{cases} \tag{2}$$

$$z_i = \frac{s_i - \mu_c}{\sigma_c}, \qquad m_i = \frac{|s_i - \tau_c|}{\sigma_c} \tag{3}$$

The proposal $a_i$ is the vision agent’s action; $z_i$ is a category-normalized score, and $m_i$, the distance from the decision threshold in validation-normal standard deviations, serves as the perception model’s confidence. The governance layer receives only $(a_i, z_i, m_i)$; ground truth, anomaly type, category and image identity are never features. The 0.95 quantile corresponds to a nominal 5% false-alarm rate on normal parts and was fixed before any test evaluation.

Table **1** summarizes the perception layer. Image-level AUROC ranges from 0.704 to 0.925, and logical anomalies are harder than structural ones (macro-averaged AUROC 0.772 vs. 0.870). At the fixed operating point 68.0% of proposals are correct: 47.7% of anomalous parts are proposed *good* and 4.9% of good parts are proposed *defective*, with misses concentrated in logical anomalies and in three categories (Fig. **3**, Appendix). The two proposal classes therefore differ sharply in reliability: a *defective* proposal (reject the part) is wrong in 5.1% of cases (28/547), a *good* proposal (release the part) in 46.4% (474/1,021). This asymmetry, a property of the fixed perception layer, is the empirical reason authority is scoped by action class (Section 3.3).

**Table 1.** MVTec LOCO AD test split and the fixed PatchCore perception layer. $\tau_c$: 0.95 quantile of validation-normal scores. Miss: anomalies proposed good; false alarm: good parts proposed defective

| Category | Good | Logical | Struct. | AUROC all | AUROC log. | AUROC str. | $\tau_c$ | Miss | False alarm |
|---|---|---|---|---|---|---|---|---|---|
| breakfast box | 102 | 83 | 90 | 0.857 | 0.864 | 0.851 | 43.43 | 0.277 | 0.078 |
| juice bottle | 94 | 142 | 94 | 0.925 | 0.908 | 0.950 | 33.78 | 0.148 | 0.085 |
| pushpins | 138 | 91 | 81 | 0.741 | 0.696 | 0.792 | 43.03 | 0.657 | 0.051 |
| screw bag | 122 | 137 | 82 | 0.704 | 0.611 | 0.861 | 51.95 | 0.808 | 0.016 |
| splicing connectors | 119 | 108 | 85 | 0.833 | 0.782 | 0.898 | 41.66 | 0.523 | 0.025 |
| All (AUROC: macro) | 575 | 561 | 432 | 0.812 | 0.772 | 0.870 | – | 0.477 | 0.049 |

### 3.5 Experimental Conditions and Evaluation

The three preregistered experiments shared frozen PatchCore records and a simulated reviewer. Experiment 1 characterized the existing agent-level agreement gate descriptively. Experiment 2 changed its recommendation threshold for qualification and compared autonomous error at matched coverage. Experiment 3 used per-class certification and compared withdrawal with a static twin on paired shift and stationary streams. The preregistration tags record the frozen configurations and analysis rules. Appendix Table 5 summarizes the designs.

**Simulated reviewer and learned reliability.** A deterministic oracle approved a proposal if and only if it matched the ground truth $y_i$, so the final decision $\hat{y}_i$ is $a_i$ for an autonomously executed item ($i \in A$) and $y_i$ for a human-reviewed one ($i \in H$). The governance layer never substitutes its own label, and automatic rejection is disabled. Human decisions supplied training and qualification evidence; autonomous decisions receive no downstream feedback. AMP estimated the probability that a human approves the proposal,

$$p_i = \hat{P}(h_i = \text{approve} \mid \varphi_i) = \Lambda(\gamma(w^\top \varphi_i + b) + \beta) \tag{4}$$

where $\varphi_i = (\mathbb{1}[a_i = \text{good}], \mathbb{1}[a_i = \text{defective}], z_i, m_i)$, $\Lambda$ is the logistic function and $(\gamma, \beta)$ are Platt-scaling parameters (logistic regression with a fixed training seed). The proposal indicators allow class-specific offsets, while the signed score and absolute margin together allow different slopes on either side of the detector’s decision threshold on the log-odds scale. The resulting estimate represents the probability of human approval (decision reliability), rather than a new prediction of the part’s class. The simulator triggered AMP’s lifecycle evaluation (a “tick”) every 10 items and let all resulting jobs and approvals settle, so stage transitions depended only on stream position.

**Evaluation metrics.** For a run with $N$ decisions we report useful autonomy $U$, autonomous risk $R_{\text{aut}}$, HITL burden $B = |H|/N$ and final accuracy:

$$U = \sum_{i \in A} \mathbb{1}[a_i = y_i], \quad R_{\mathrm{aut}} = \frac{1}{|A|} \sum_{i \in A} \mathbb{1}[a_i \neq y_i] \tag{5}$$

$$\mathrm{Acc} = \frac{1}{N} \sum_{i=1}^{N} \mathbb{1}[\hat{y}_i = y_i] = 1 - \frac{|A|}{N} R_{\mathrm{aut}} \tag{6}$$

The identity in Eq. 6 holds because the reviewer is always correct: final accuracy approaches 1 whenever most work is routed to humans, so it is always reported together with HITL burden and autonomous risk. Autonomous errors are split into *escapes* (an anomalous part released as *good*) and false rejections (a good part rejected).

**Experiments 1 and 2: stage-based qualification.** Each category represented an independent inspection station with its own agent (five seeded stream orders; 25 runs of 275–341 items). After the first model was trained on 80 human-reviewed items (Stage 0), every item was still reviewed in Stage 1 while AMP’s recommendation $r_i(\theta) = \text{approve}$ iff $p_i \geq \theta$ was compared with the reviewer. The agent was promoted to Stage 2 when cumulative agreement reached 0.70, together with recent-window and safety gates (Eq. 19, Appendix), and in Stage 2 an item executed autonomously iff $p_i \geq 0.90$ and it was not selected as a probe. Experiment 1 computed cumulative agreement with $\theta_{\mathrm{cum}} = 0.90$, the execution threshold; Experiment 2 changed only this parameter, to the displayed recommendation ($\theta_{\mathrm{cum}} = 0.65$).

**Reference conditions.** All conditions used the same records: (A) a human oracle reviewed every item; (B) model only executed every proposal; (C) static HITL, a selective-prediction baseline, deferred an item iff its perception confidence lies within a fixed band around the threshold,

$$\mathrm{defer}_i \Leftrightarrow m_i < \delta \tag{7}$$

with $\delta = 1.0$ fixed without test labels. Static HITL at *matched coverage* executed, within the same Stage 2 window, the $k_r$ items with the largest $m_i$, where $k_r$ is the number of autonomous executions of AMP in run $r$; it had no free parameter. Experiment 2’s primary endpoint was the difference $\Delta$ between the pooled autonomous error rates of AMP and of static HITL at matched coverage (Eq. 22, Appendix), read with a preregistered rule: *consistent* if $\Delta \leq 0$ and the upper bound of its 95% run-bootstrap interval is below 0.05, *contradicting* if the lower bound is above 0, and *inconclusive* otherwise.

**Experiment 3: authority under a controlled reliability change.** We pooled all five categories into one agent (a multi-product inspection cell), because good images are the binding supply. Each run used a 630-item stream (Fig. **4**, Appendix): items 1–380 contain good parts and structural anomalies at 10% prevalence; in the *shift* arm, items 381–630 add a new failure mode (60% good, 10% structural, 30% logical), and in the *stationary* arm the pre-change regime continues. Both arms of a seed shared the same pre-change stream. The change was unannounced, and all input fields were unchanged: logical anomalies that PatchCore scores as normal fall among the high-margin *good* proposals AMP can authorize, so only human evidence can reveal that the release action has become unreliable. The change was constructed and also raised anomaly prevalence from 10% to 40%.

**Selective-risk qualification.** Experiment 3 enabled the per-class authority of Section 3.3 with action class $c_i = a_i$: *good* (release the part) and *defective* (reject it). Let $E_c$ be the human-labelled decisions of class $c$ scored by the current model since the class’s evidence start (model activation or last revocation). While a class was unauthorized, all its items were human-reviewed, so $E_c$ was a prospective, unselected sample on which the model was never trained. For a candidate threshold $t$, the would-be-authorized slice and its errors are

$$S_t = \{i \in E_c : p_i \geq t\}, \quad n_t = |S_t|, \quad k_t = \sum_{i \in S_t} \mathbb{1}[h_i = \text{reject}] \tag{8}$$

Uncertainty is quantified with exact one-sided Clopper–Pearson bounds [10] at confidence $1 - \alpha = 0.95$:

$$\mathrm{UCB}_{1-\alpha}(k, n) = F^{-1}(1 - \alpha;\, k + 1, n - k) \tag{9}$$

$$\mathrm{LCB}_{1-\alpha}(k, n) = F^{-1}(\alpha;\, k, n - k + 1) \tag{10}$$

where $F^{-1}(q;\, u, v)$ is the $q$-quantile of the $\mathrm{Beta}(u, v)$ distribution, with $\mathrm{UCB} = 1$ when $k = n$ and $\mathrm{LCB} = 0$ when $k = 0$. A threshold passes when the slice is large enough and its upper bound is within the class risk budget $\varepsilon_c$:

$$\mathrm{pass}(t) \Leftrightarrow n_t \geq n_{\min} \wedge \mathrm{UCB}_{0.95}(k_t, n_t) \leq \varepsilon_c \tag{11}$$

The grid $t_1 > t_2 > \ldots > t_G$ is tested from the strictest value downwards and stops at the first failure (fixed-sequence testing [2]). The certified threshold is

$$\theta_c = t_{j^*}, \quad j^* = \max\{j : \mathrm{pass}(t_1) \wedge \ldots \wedge \mathrm{pass}(t_j)\} \tag{12}$$

If the strictest threshold fails, the class remains unauthorized. A passing threshold makes the class eligible for administrative approval. Under the binomial sampling assumptions, fixed-sequence testing controls the probability of certifying any threshold whose true slice error exceeds the budget at 5% within one evaluation of one action class. AMP reevaluated qualification at each tick while a class was unauthorized, without a stream-wide multiplicity correction. At a 10% budget, a slice of 30–45 rows must have zero rejected proposals, while a slice of 100 may have up to four (see Fig. 5a). Uniformly high scores alone cannot satisfy this observed-risk check.

**Per-decision authorization and monitoring.** Qualification makes a class eligible; each proposal is still authorized individually. With $\mathrm{Auth}_c$ denoting that class $c = a_i$ is currently authorized for the active model and policy version,

$$g_i = \begin{cases} \text{execute, if } \text{Auth}_c \wedge p_i \geq \theta_c \wedge \kappa_i \wedge \neg\pi_i \\ \text{probe (human), if } \text{Auth}_c \wedge p_i \geq \theta_c \wedge \kappa_i \wedge \pi_i \\ \text{fallback (human review), otherwise} \end{cases} \tag{13}$$

Probes follow a deterministic counter schedule at rate 0.3 over the eligible decisions of the class (Appendix). The simulated reviewer labelled these probes. Their schedule was set independently of observed outcomes. Let $K_p$ of $n_p$ probes since authorization, and $K_W$ of the most recent $n_W = \min(W, n_p)$ probes ($W = 20$), be rejected. The class is revoked at a tick iff

$$\text{revoke}_c \Leftrightarrow \text{LCB}_{0.95}(K_p, n_p) > \varepsilon_c \vee \left[ n_p \geq 10 \wedge \text{LCB}_{0.95}(K_W, n_W) > \varepsilon_c \right] \tag{14}$$

Equation 14 defines two monitoring triggers, evaluated at each tick. The cumulative rule was already part of AMP. We added the recent-window rule before preregistration because clean pre-change history diluted cumulative errors in planning. The model was frozen after first activation, and monitoring used only probes (Appendix Table 6). Revocation resets the evidence window. Fresh certification and approval are required to restore authority.

Comparators and endpoints. Comparators were computed offline from the logs. The primary comparator, T1, shared AMP’s first release authorization, execution threshold, and probe schedule. Revocation was the sole policy difference. T0 executed proposals above the same threshold without probes. TM applied the certification rule to the raw margin (Appendix). A run was eligible if its first model was accepted and release was authorized by item 380. Eligibility therefore depended only on pre-change events. For system s, the post-change escapes in a run are

$$E_X = \sum_{i=381}^{630} \mathbb{1}[g_i^X = \text{execute} \wedge a_i = \text{good} \wedge y_i = \text{defective}] \tag{15}$$

and the primary effect size, pooled over the set $R_{\text{shift}}$ of eligible shift-arm runs, is the escape ratio

$$\rho = \frac{\sum_{r \in R_{\text{shift}}} E_{\text{gov},r}}{\sum_{r \in R_{\text{shift}}} E_{\text{T1},r}} \tag{16}$$

$\text{H}_1$ holds iff the one-sided 95% upper bound $U_{0.95}(\rho)$ from a run-level percentile bootstrap (10,000 resamples) is below 1. $\text{H}_2$ concerns the stationary arm and requires both (a) revocation of the *good* class in at most 10% of eligible runs and (b) a pooled autonomous release error within budget:

$$R_{\text{good}} = \frac{\sum_i \mathbb{1}[g_i = \text{execute} \wedge a_i = \text{good} \wedge y_i = \text{defective}]}{\sum_i \mathbb{1}[g_i = \text{execute} \wedge a_i = \text{good}]} \leq 0.10 \tag{17}$$

The experiment succeeds iff $\text{H}_1$ and $\text{H}_2$ both hold. Budget compliance under the shift is not claimed: probe-based monitoring can reduce exposure after a change but cannot prevent the errors made before the change is detected. We ran twelve seeds per arm, with preregistered top-up seeds if fewer than ten runs are eligible; planning and pilot details are in the Appendix.

# 4 Results and Observations

The results follow the research questions. RQ1 (Section 4.2): learned decision reliability did not by itself yield autonomous authority. RQ2 (Sections 4.3–4.4): changing only the qualification gate changed promotion without relaxing the per-decision threshold, so the two decisions are separable; in one window a uniformly high score made the threshold nonselective, and the authority that emerged was action-specific (exploratory). RQ3 (Section 4.5): revocation reduced wrong autonomous releases under a controlled shift and withdrew no authority in the stationary arm, but release error stayed above budget.

## 4.1 Vision Reliability Establishes the Need for Governed Authority

The fixed detector offers useful but uneven perception (Table **1**); executing every proposal would have released 474 of the 993 anomalous parts. A fixed confidence band does not remove this risk where perception is weakest. Static HITL at $\delta = 1.0$ (Eq. 7) executed 76.1% of decisions autonomously with an autonomous error rate of 0.279 (Table **2**). Because logical anomalies that PatchCore scores as normal lie far from the threshold, 77.9% of them were executed autonomously, and 51.9% of those executions were wrong. Perception confidence identifies uncertain images, not unreliable actions.

## 4.2 Learning Reliability Does Not Automatically Produce Useful Authority

In Experiment 1, AMP’s estimate of approval distinguished correct from incorrect proposals (per-run AUROC 0.70–0.84 versus 0.58–0.82 for the raw margin). All 25 runs reached Stage 1 at item 81, but only one reached Stage 2. The reviewer made 98.1% of the 7,840 decisions (Table 2), which accounts for the final accuracy of 0.997 (Eq. 6).

**Table 2.** Full-stream comparison, Experiments 1–2. D1/D2: mean ± SD over five stream orders. Autonomous risk: errors / autonomous decisions

| Condition | Accuracy | Escape rate | False-rej. rate | Autonomous rate | HITL burden | Autonomous risk |
|---|---|---|---|---|---|---|
| A Human oracle | 1.000 | 0.000 | 0.000 | 0.000 | 1.000 | – |
| B Model only | 0.680 | 0.477 | 0.049 | 1.000 | 0.000 | 0.320 (502/1,568) |
| C Static HITL, $\delta = 1.0$ | 0.788 | 0.329 | 0.010 | 0.761 | 0.239 | 0.279 (333/1,193) |
| D1 AMP, Exp. 1 | 0.997 ± 0.007 | 0.004 ± 0.009 | 0.002 ± 0.004 | 0.019 ± 0.042 | 0.981 ± 0.042 | 0.168 (25/149) |
| D2 AMP, Exp. 2 | 0.996 ± 0.008 | 0.005 ± 0.010 | 0.003 ± 0.004 | 0.063 ± 0.024 | 0.937 ± 0.024 | 0.065 (32/491) |

The cause was the qualification rule. In every non-promoting run the cumulative-agreement gate (Eq. 19) failed at every tick once its sample requirement was met: it compared the reviewer with a recommendation at the execution threshold $\theta_{\text{cum}} =$ 0.90, which few items cleared, so agreement stayed at 0.44–0.67 even where the probability ranked reliability well (Appendix). The single promotion was a boundary case in which every probability exceeded 0.916. In its Stage 2 window AMP executed 149 of 170 items with 25 errors, against 16 for static HITL at the same coverage and 29 for model only. Learning reliability, deciding when the evidence suffices for authority, and making authority selective are therefore separate problems.

## 4.3 Experiment 2: Matched Coverage and Stage Promotion

The preregistered primary comparison at matched coverage was inconclusive. Across the same nine Stage 2 windows, AMP made 32 errors in 491 autonomous executions (6.5%), and static HITL made 25 in 491 (5.1%). The pooled difference was +1.4 percentage points (95% run-bootstrap interval: −1.9 to +3.8 percentage points; Eq. 22). Appendix Table 7 gives the per-window counts.

The promotion result was descriptive by preregistration. Experiment 2 changed the recommendation threshold used by the cumulative agreement gate from 0.90 to 0.65. Agreement rose in 24 of 25 paired cells (Fig. 1a), and promotion rose from 1 to 9 of 25 runs. All promotions occurred at item 161, the first eligible evaluation. The per-decision threshold remained 0.90 and every autonomous decision met it. Overall autonomy increased from 1.9% to 6.3% (Table 2). Six promoted runs returned to Stage 1 after an accepted retrain, and none regained Stage 2.

The nine windows were heterogeneous (Appendix Fig. 6). In eight, AMP executed 17–49% of items with at most two errors each. In juice bottle s4, the first model gave every item the same approval probability above 0.90. AMP executed 154 of 170 items and made 28 of the 32 pooled errors. This case motivated checking observed risk on the slice that would execute (Eqs. 8–12). The breakdown by action clarifies where the errors occurred.

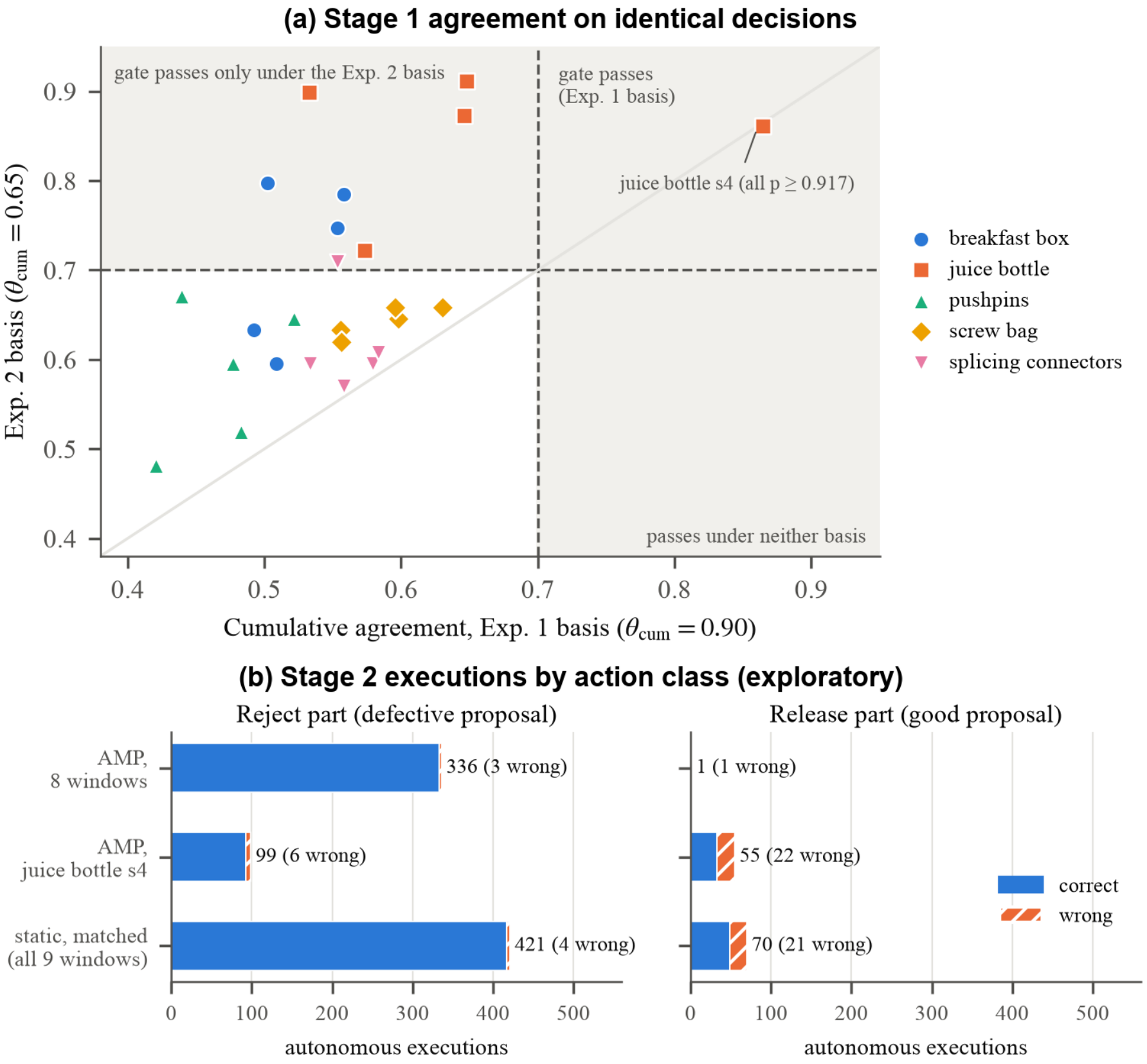

**Fig. 1.** Experiment 2. (a) Paired Stage 1 agreement, with the 0.70 promotion gate. (b) Executions by action, with a post-hoc split for juice bottle s4.

## 4.4 Exploratory Analysis by Action Class

Figure 1b shows the exploratory breakdown of Experiment 2’s autonomous executions. The split that singles out juice bottle s4 was made post hoc. Across the other eight windows, 336 of AMP’s 337 executions were reject decisions, with three errors. The one autonomous release was wrong. In juice bottle s4, AMP released 55 parts, including 22 anomalous parts. Across all nine windows, static HITL at matched coverage released 70 parts, including 21 anomalous parts.

The contrast motivated separate permissions for release and rejection. In Experiment 3’s 10%-prevalence pre-change stream, AMP authorized release in every run whose first model was accepted. The reject class was authorized in one of 24 runs and never executed autonomously. The prospective withdrawal test therefore concerns release authority.

## 4.5 Monitoring and Withdrawal Under Reliability Change

All 24 Experiment 3 runs completed. Initial model acceptance failed for seeds 9 and 11, leaving 10 eligible runs per arm. Within each paired seed, routing before the change was identical, and one model version scored every decision. AMP authorized release between items 190 and 280 at thresholds from 0.70 to 0.97 (Appendix Table 8).

Primary endpoint. Revocation reduced wrong autonomous releases from 206 to 128 (38%) relative to T1. Post-change error among autonomous releases was 22.8% with AMP and 22.9% with T1, both above the 10% budget (Table 3). The escape ratio was 0.621 (one-sided 95% run-bootstrap upper bound: 0.816), meeting the shift-arm criterion. AMP withdrew no authority in the 10 eligible stationary runs, and stationary release error was 3.4%. Both stationary criteria were met.

Mechanism. AMP revoked release authority in six of ten shift runs. The recent-window rule triggered all six revocations (Eq. 14), at a median of 98 items after the change among those runs (range 70–230) and after a median of 17 post-change probes. In those six runs AMP made 63 escapes versus 141 for T1. Of AMP’s 63 escapes, 62 preceded revocation and one was already in flight. In the other four runs both systems made 65 escapes. Figure 2 shows how the difference accumulated.

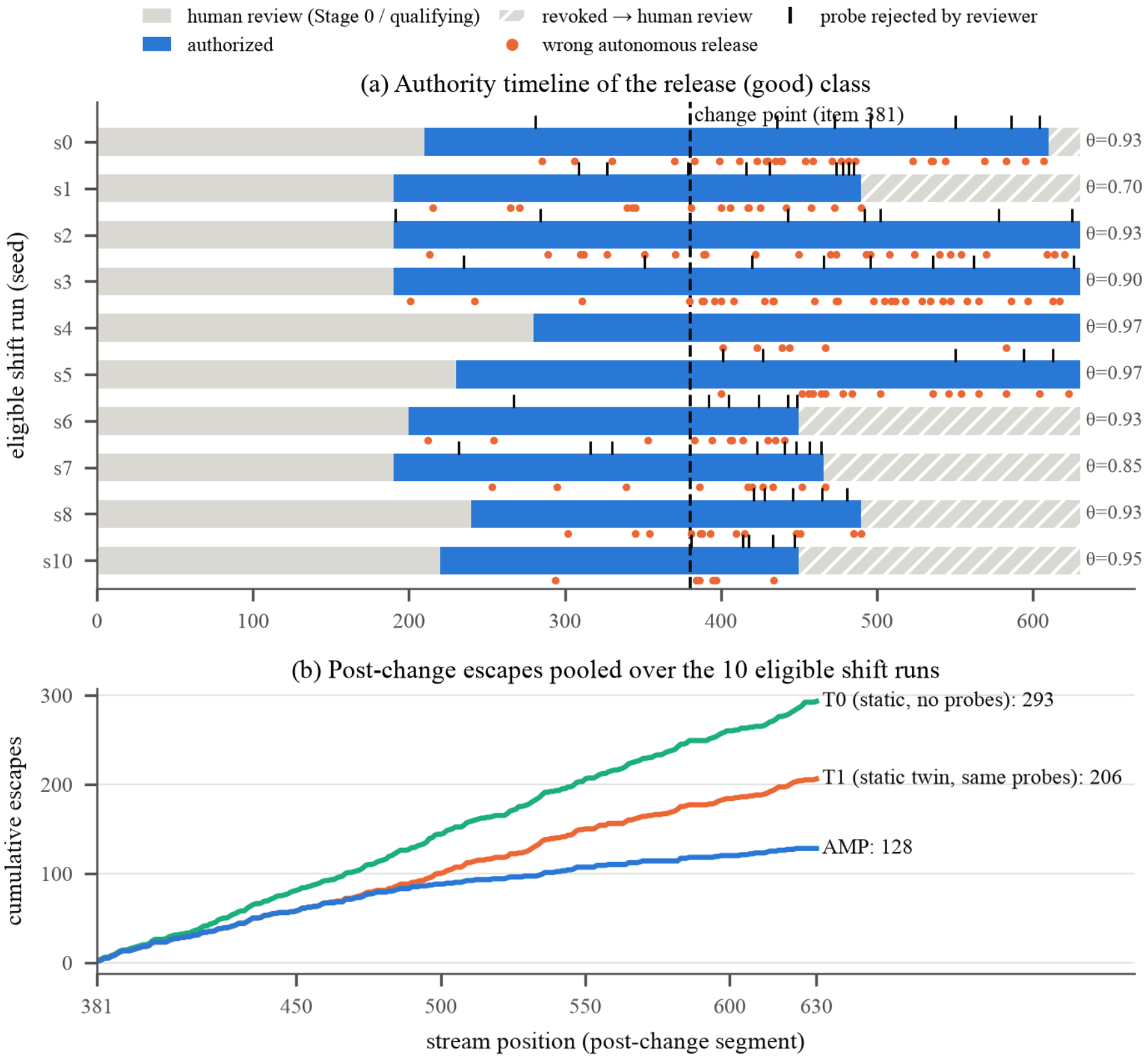

**Fig. 2.** Experiment 3, shift arm. (a) Release-class authority per eligible run, with wrong autonomous releases (dots) and rejected probes (ticks). (b) Cumulative post-change escapes over the ten runs

Residual risk and review burden. AMP routed more decisions to review after the change. Its human-review share across the shift runs rose to 79.5% compared with 74.1% for T1, while whole-run autonomous release error was 12.3%. Four runs reached the end of the shift without revocation. One additional run revoked at item 230 after the change and avoided one escape. With a 10% budget, a full 20-probe window needed five rejections to trigger revocation. At a true slice error of 20–25%, a full window reached that threshold with probability 0.37–0.59 (Fig. 5b). Revocation was therefore less frequent than planning predicted (six of ten runs, against a planned probability of 0.82), although its median timing was close to the planned 100 items.

**Table 3.** Experiment 3, release class, 10 eligible runs per arm. Error: wrong / executed autonomous releases before, after and over the whole run (budget 0.10)

| Arm | System | Escapes post | Error pre | Error post | Error run | Correct auton. | Human share |
| --- | --- | --- | --- | --- | --- | --- | --- |
| shift | AMP | 128 | 0.042 | 0.228 | 0.123 | 1,135 | 0.795 |
| shift | T1 | 206 | 0.042 | 0.229 | 0.145 | 1,394 | 0.741 |
| shift | T0 | 293 | 0.041 | 0.228 | 0.144 | 2,000 | 0.629 |
| stationary | AMP | 30 | 0.042 | 0.028 | 0.034 | 1,741 | 0.714 |
| stationary | T1 | 30 | 0.042 | 0.028 | 0.034 | 1,741 | 0.714 |
| stationary | T0 | 40 | 0.041 | 0.026 | 0.032 | 2,498 | 0.590 |

The no-probe comparator T0 had 293 escapes. Its comparison with AMP combines the effects of probing and revocation. The raw-margin comparator TM did not qualify in three runs. The appendix gives its results and documents a post-hoc event-timing correction that changed the secondary revocation count from five to six and left the preregistered verdict intact.

## 4.6 Autonomy, Risk, and Human Oversight

Table 4 summarizes autonomy, autonomous error, and reviewer workload. Compare systems within each experiment because the streams had different anomaly prevalence. In the stationary arm, AMP executed 28.6% of decisions autonomously, with 3.4% autonomous risk.

**Table 4.** Autonomy, autonomous risk and HITL burden (Experiments 1–2: 7,840 decisions; Experiment 3: 6,300 per arm). Compare within, not across, experiments

| Setting | System | Autonomy | Auton. risk | HITL burden |
| --- | --- | --- | --- | --- |
| Exp. 1–2 (full stream) | Model only | 1.000 | 0.320 | 0.000 |
| | *Static HITL,* $\delta = 1.0$ | 0.761 | 0.279 | 0.239 |
| | AMP, Exp. 1 | 0.019 | 0.168 | 0.981 |
| | AMP, Exp. 2 | 0.063 | 0.065 | 0.937 |
| Exp. 3, stationary arm | T0 | 0.410 | 0.032 | 0.590 |
| | AMP (= T1) | 0.286 | 0.034 | 0.714 |
| Exp. 3, shift arm | T0 | 0.371 | 0.144 | 0.629 |
| | T1 | 0.259 | 0.145 | 0.741 |
| | AMP | 0.205 | 0.123 | 0.795 |

Experiment 3’s review burden includes the 150-item Stage 0, qualification, and probing. In the stationary arm, review accounted for 71.4% of decisions with AMP and 59.0% with the no-probe T0. In the shift arm, probes supplied the evidence for all six revocations.

# 5 Discussion and Future Work

The formative experiments exposed two issues with stage-based authorization: a learned ranking can coexist with little autonomy, and a uniformly high score can make a fixed threshold nonselective. Experiment 3 provides prospective evidence about the effect of withdrawing release authority. The similar post-change release error rates point to how the escape count fell: AMP stopped executing some releases and routed them to review.

Probe availability limited detection. At a 30% probe rate, some release thresholds yielded only 10–17 post-change probes. Follow-up studies could test higher probe rates, sequential change detection [13], downstream outcome feedback, or known changeovers as requalification triggers. The same twin design could measure how each option trades reviewer workload against exposure.

The statistical guarantee applies separately to each qualification evaluation. Repeated ticks were uncorrected, and the monitoring results are empirical. Stream-wide guarantees would require a procedure designed for repeated evaluation, such as alpha-spending or an anytime-valid method. Experiment 3 assessed withdrawal with a frozen model. No revoked class regained authority, and requalification after a model change was examined only in engineering tests.

External validity is limited by one benchmark, one untuned PatchCore configuration, a shared image pool, and a perfect, instantaneous simulated reviewer. Experiments 1–2 used the 63.3%-anomaly benchmark split. Experiment 3’s constructed change added logical anomalies and raised prevalence from 10% to 40%, coupling changes in defect mix and base rate. Ten runs per arm were eligible, and the 10% budget was chosen for the evidence available in the experiment. Tests with alternative detectors, changed acquisition conditions such as MVTec AD 2 [16], and fallible or delayed reviewers would help estimate how detection time, staffing demand, and risk transfer to other settings.

# 6 Conclusion

We used AMP to test a governance lifecycle in which a vision model proposes an action and policy governs authority to execute it. The formative experiments informed action-specific qualification. The prospective shift test isolated the contribution of withdrawal for the release action.

Revocation reduced wrong autonomous releases from 206 to 128 (38%) relative to the static twin. Post-change release error was 22.8% with AMP and 22.9% with the twin, both above the 10% budget. No revocations occurred in ten eligible stationary runs. Faster detection and reliable restoration of authority remain open.

Code and data availability. The simulator, analysis code, frozen configurations, and per-decision records are available in the public study repository (github.com/edwardgem/vision-autonomy). Preregistration tags: prereg-v1, prereg-v1.1, prereg-exp2-v1, prereg-exp3-v1. The released records support regeneration of the reported results.

New study runs require a separate AMP instance. Code is licensed under Apache 2.0 and data derived from MVTec LOCO AD under CC BY-NC-SA 4.0.

**Declaration on Generative AI.** Generative AI tools were used to assist with coding, running and monitoring the experiments, language refinement, and editorial review. No images or data were generated by AI. The authors reviewed all AI-assisted output and take full responsibility for the study design, analysis, interpretation, results, and final manuscript.

# Appendix

**Perception layer.** Fig. **3** breaks the proposal error down by category and anomaly type. Validation- and test-normal score distributions differ modestly (Kolmogorov–Smirnov $p < 0.05$ in three of five categories), so the realized false-alarm rate is not exactly 5%. The default non-square resize distorts the aspect ratio of some categories; it is retained to avoid tuning the perception layer.

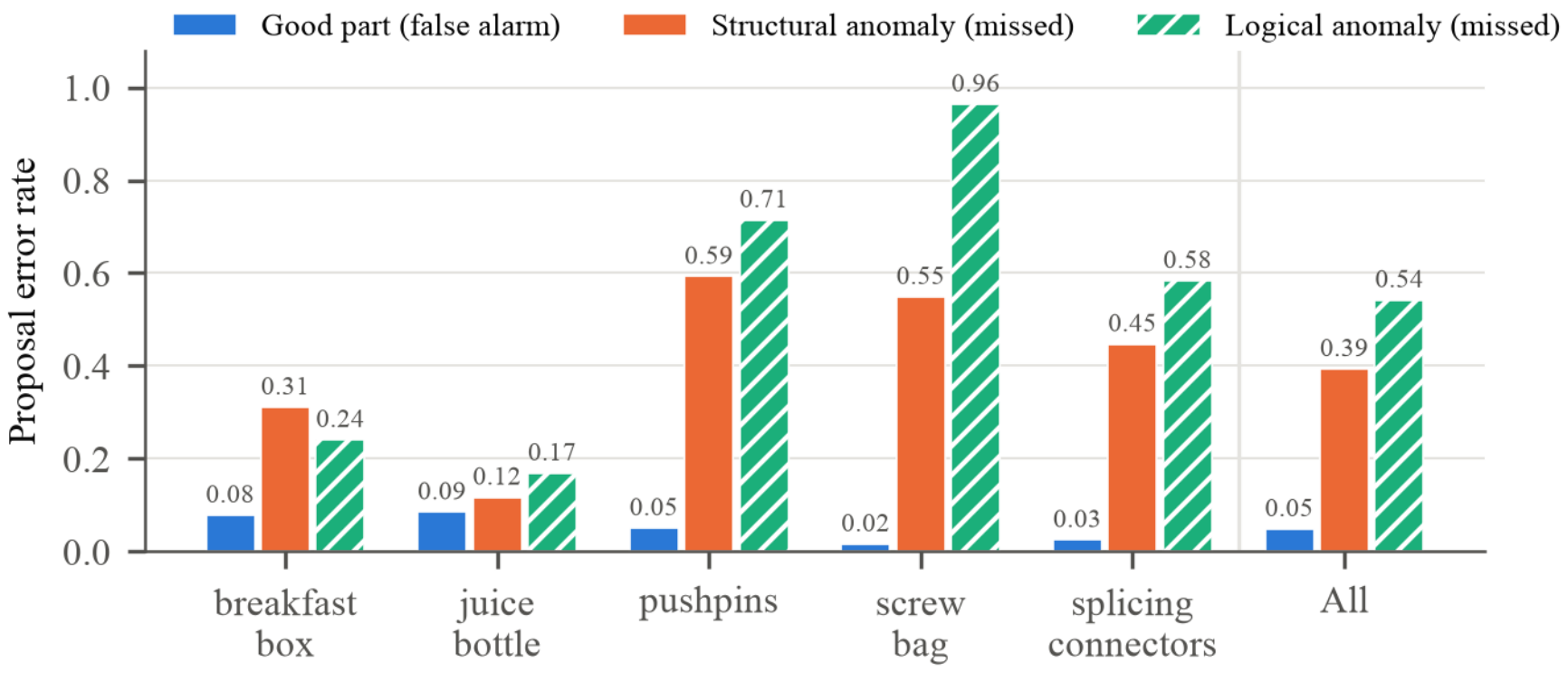

**Fig. 3.** Proposal error by category and ground-truth type (1,568 test images). Blue: false alarms; orange and hatched green: anomalies proposed good

**Experimental designs.** Table **5** summarizes the three experiments.

**Table 5.** Experimental sequence. All experiments use the identical frozen proposals and signals (Eqs. 2–3) and the same simulated reviewer

| | Experiment 1 | Experiment 2 | Experiment 3 |
|---|---|---|---|
| *Agents, streams* | One agent per category; 5 categories × 5 stream orders = 25 runs of 275–341 items | The same 25 cells and streams (paired with Exp. 1) | One pooled agent per run; 630-item constructed stream; 2 arms × 12 seeds (top-up ≤ 16) |
| *Stage 0* | 80 human rows | 80 human rows | 150 human rows |
| *Qualification* | Agent-level gates, Eq. 19; cumulative agreement at $\theta = 0.90$ | As Exp. 1, but cumulative agreement at $\theta = 0.65$ | Per-class selective-risk certification, Eqs. 8–12; $\varepsilon_c = 0.10$ |
| *Execution* | Stage 2 and $p_i \geq 0.90$, not probed (Eq. 21) | Unchanged ($p_i \geq 0.90$) | Class authorized and $p_i \geq \theta_c$, not probed (Eq. 13) |
| *Monitoring* | 10% probes (≥ 2 per day); no consequence | Unchanged | 30% counter-scheduled probes; revocation rule Eq. 14 |
| *Model updates* | Retrain after 80 Stage 2 human rows; accepted retrain re-enters Stage 1 | Unchanged | Frozen after first activation |
| *Comparators* | Oracle, model-only, static HITL (Eq. 7) | As Exp. 1; static HITL at matched coverage | Static twin T1 (primary), T0, margin twin TM |
| *Primary endpoint* | Descriptive | $\Delta$, Eq. 22 | $\rho$, Eq. 16 |

**Experiment 3 design and monitoring.** Fig. **4** shows the stream design, Fig. **5** the exact certification requirement and revocation power, and Table **6** the frozen policy. Probes are selected by a deterministic counter over the eligible decisions of a class since authorization: the $j$-th eligible decision is probed iff fewer than $q(j)$ probes have been taken, with

$$q(j) = \min\{j, \max(\lceil \rho_0 \min(j, 50) + \rho\,(j - 50)^+ \rceil, 2\lfloor j/50 \rfloor)\} \tag{18}$$

and $\rho_0 = \rho = 0.3$. In planning, the recent-window rule raised the probability of revocation after the change from 0.43 to 0.82. The planning simulation gave an assurance (the probability that the success rule passes) of 0.965 at twelve seeds per arm. One pilot run per arm, excluded from all analyses, was used only to apply two adjustment rules fixed before its results were seen; it triggered only the extension of the threshold grid to 0.75 and 0.70. The first model is accepted by a sanity check on its held-out split (AUROC ≥ 0.55).

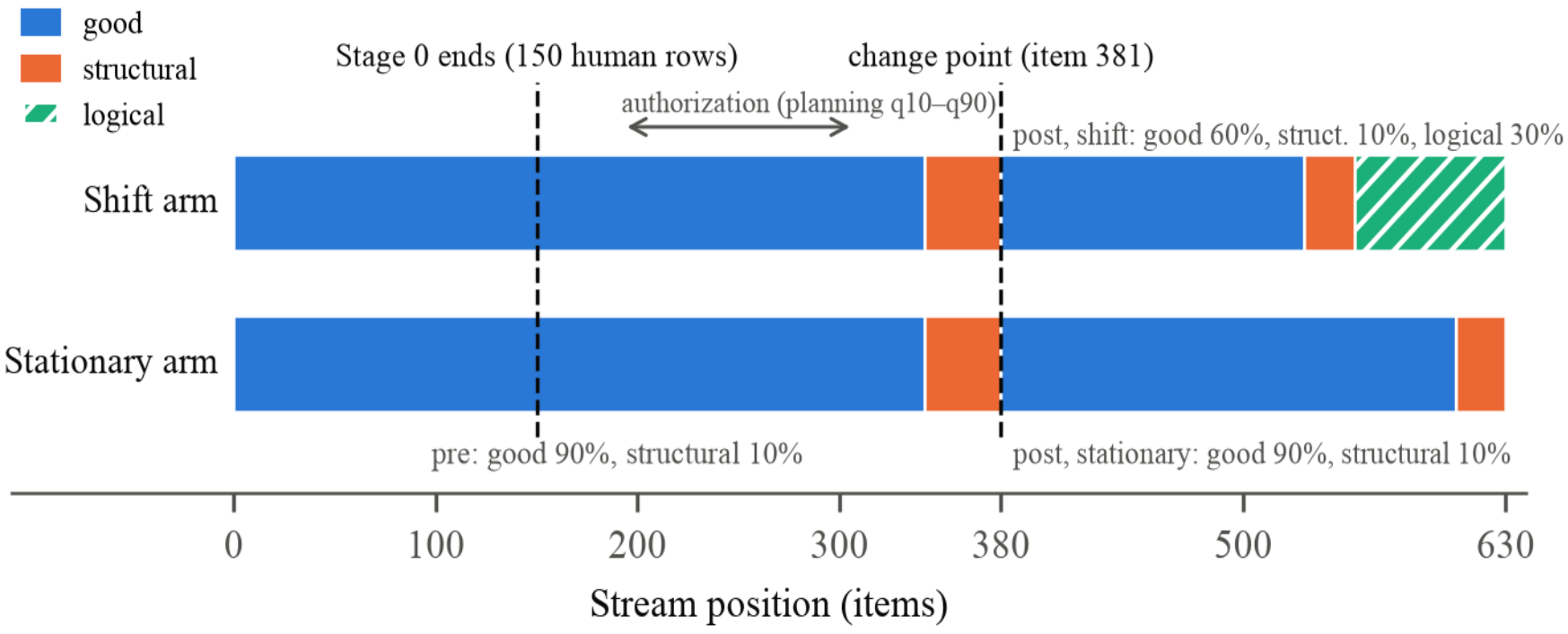

**Fig. 4.** Experiment 3 stream design. Per run: pre 342 good + 38 structural; post, shift 150 good + 25 structural + 75 logical; post, stationary 225 good + 25 structural

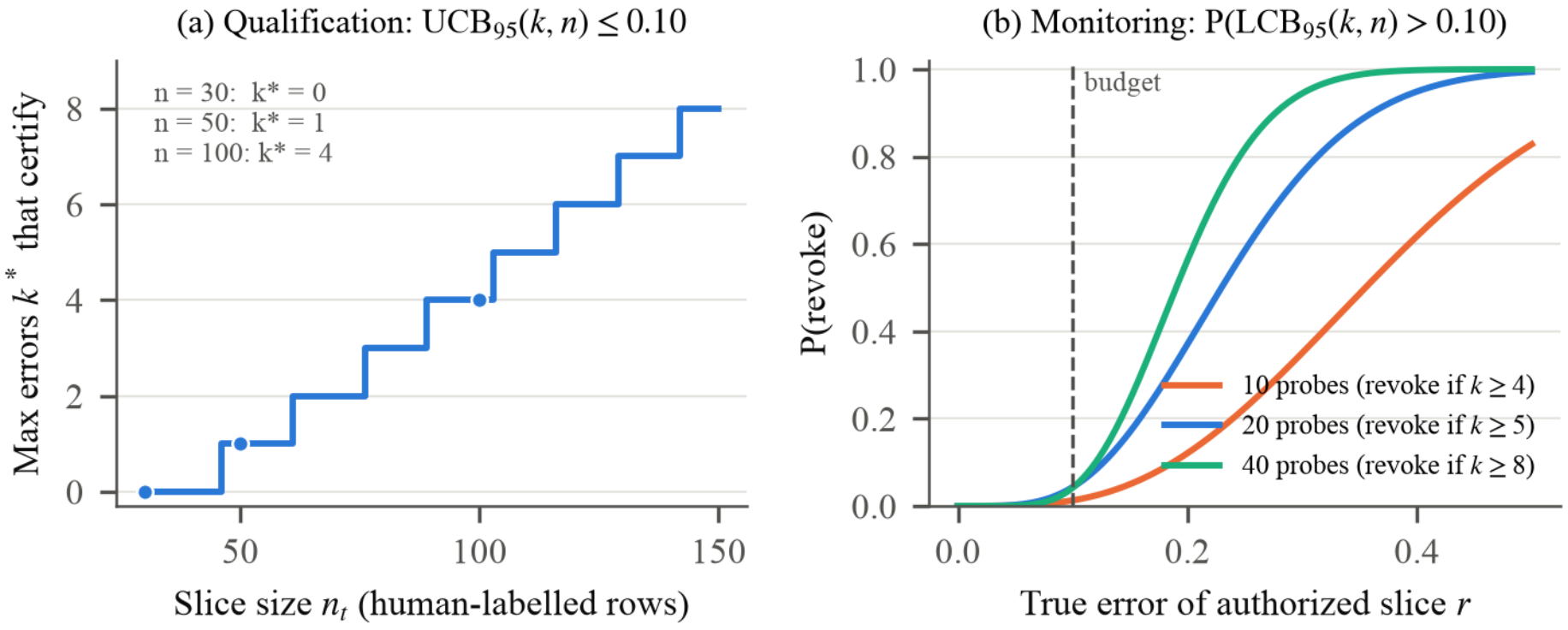

**Fig. 5.** Experiment 3 rules at $\varepsilon = 0.10$, 95%: (a) most rejected proposals that still certify (Eq. 11); (b) probability that $n$ probes trigger revocation (Eq. 14)

**Table 6.** Frozen Experiment 3 authority policy (identical for both action classes)

| Parameter | Value |
| --- | --- |
| Action classes (class key: proposal) | *good* (release), *defective* (reject); unknown → never autonomous |
| Threshold grid | certified from the grid 0.99, 0.98, 0.97, 0.95, 0.93, 0.90, 0.85, 0.80, 0.75, 0.70 |
| Risk budget $\varepsilon_c$ / confidence $1 - \alpha$ | 0.10 / 0.95 |
| Minimum slice $n_{\min}$ | 30 human-labelled rows |
| Authorization | fixed-sequence certification + administrative approval |
| Fallback when not authorized | human review (HITL) |
| Probe rate $\rho_0 / \rho$ | 0.3 (first 50 eligible decisions) / 0.3; at least 2 per 50 |
| Revocation | cumulative or recent-window (≥ 10 probes, $W = 20$) LCB > $\varepsilon_c$ |
| Stage 0 (first model) | 150 human rows; model frozen after activation |
| Requalification triggers | model activation, policy change, revocation |

Reproducibility controls. Run manifests record governance and experiment commits, hashes of frozen files, parameter values, and random seeds. Integrity checks reconcile inputs with requests and ticks, and verify that AMP never reversed a proposal during an autonomous execution. Preregistered infrastructure retries used a fresh agent and identical inputs. The artifact README documents the replacement of two identifiers before public release, which changed the public commit and config hashes without changing the experimental content.

**Experiments 1 and 2.** Each category’s test images are ordered by five seeded permutations. Row-count parameters are AMP’s defaults scaled by 0.4 (80 human rows before the first model, 80 Stage 1 rows before promotion is evaluated); rate and threshold parameters keep their defaults. Promotion to Stage 2 requires, at a tick,

$$n_{\mathrm{S1}} \geq 80 \wedge \mathrm{Agr}_{\mathrm{cum}}(\theta_{\mathrm{cum}}) \geq 0.70 \wedge \mathrm{Agr}_{20}(0.65) \geq 0.65 \wedge n_{\mathrm{alert}} = 0 \tag{19}$$

where the agreement over a window $W$ of Stage 1 rows is

$$\mathrm{Agr}_W(\theta) = \frac{1}{|W|} \sum_{i \in W} \mathbb{1}[r_i(\theta) = h_i] \tag{20}$$

In Experiment 1 the cumulative gate used $\theta_{\mathrm{cum}} = 0.90$ and the recent-window gate the displayed recommendation ($\theta = 0.65$); Experiment 2 uses 0.65 for both, and its Stage 1 probabilities are identical to Experiment 1’s up to the first stage divergence. In both experiments a Stage 2 item is executed autonomously iff

$$g_i = \text{execute} \Leftrightarrow p_i \geq 0.90 \wedge \kappa_i \wedge \neg \pi_i \tag{21}$$

where $\kappa_i$ indicates that hard policy criteria are met and $\pi_i$ selection as a probe (10% of Stage 2 items, at least two per day). An accepted Stage 2 retrain returns the agent to Stage 1, which ends its Stage 2 window. The primary endpoint of Experiment 2 pools autonomous errors $e_{X,r}$ over the runs that reached Stage 2:

$$r_X = \frac{\sum_r e_{X,r}}{\sum_r k_r}, \quad \Delta = r_{\text{gov}} - r_{\text{static}} \tag{22}$$

In the 24 non-promoting runs of Experiment 1, the cumulative gate failed at every eligible tick, while the recent-window gate sometimes passed and the safety gate always passed. Few Stage 1 scores reached 0.90: 4–12% for pushpins and screw bag, and 21–38% for breakfast box and splicing connectors. Table 7 and Fig. 6 show the Experiment 2 windows. At matched coverage AMP made fewer errors in two windows, more in two, and the same number in five.

**Table 7.** Experiment 2 Stage 2 windows. $k$: autonomous executions; static HITL executes the $k$ highest-margin items. Errors, with escapes in parentheses

| Run | Items | Re-entry | $k$ | Cov. | AMP errors | Static errors | Model-only err. |
| --- | --- | --- | --- | --- | --- | --- | --- |
| breakfast box s0 | 110 | 271 | 24 | 0.22 | 0 (0) | 0 (0) | 0.209 |
| breakfast box s2 | 110 | 271 | 26 | 0.24 | 0 (0) | 1 (1) | 0.173 |
| breakfast box s3 | 100 | 261 | 20 | 0.20 | 0 (0) | 0 (0) | 0.190 |
| juice bottle s0 | 140 | 301 | 53 | 0.38 | 1 (0) | 0 (0) | 0.121 |
| juice bottle s1 | 140 | 301 | 59 | 0.42 | 0 (0) | 0 (0) | 0.150 |
| juice bottle s2 | 130 | 291 | 45 | 0.35 | 0 (0) | 0 (0) | 0.131 |
| juice bottle s3 | 170 | – | 84 | 0.49 | 2 (0) | 2 (0) | 0.147 |
| juice bottle s4 | 170 | – | 154 | 0.91 | 28 (22) | 19 (17) | 0.171 |
| splicing conn. s0 | 152 | – | 26 | 0.17 | 1 (1) | 3 (3) | 0.336 |
| **Pooled** | 1,222 | 6 runs | 491 | 0.40 | 32 (23) | 25 (21) | 0.181 |

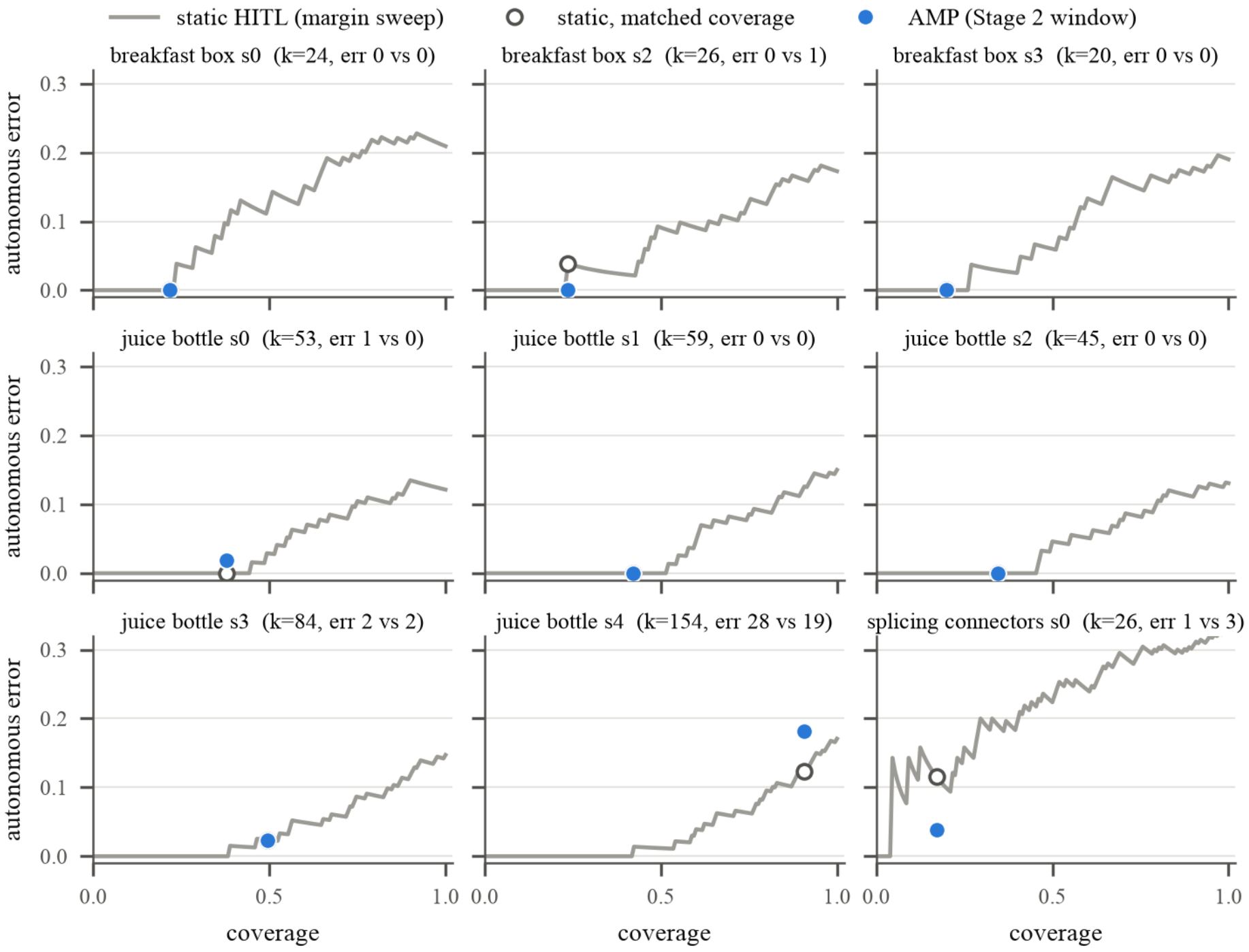

**Fig. 6.** Risk–coverage per Experiment 2 Stage 2 window: static margin sweep (grey), AMP (filled), static HITL at matched coverage (hollow)

**Experiment 3 details.** Table **8** gives per-run results. All six revocations came from the recent-window rule, after a median of 17 post-change probes; no revocation occurred before the change, and no class was re-authorized. Applied to the raw margin, the certification rule (TM) never certified in 3 of the 10 shift runs and certified at margin 0.0 in one, so the ratio against TM (0.627) mixes runs in which TM did nothing with runs in which it authorized everything. A post-hoc correction was made to how secondary analyses place authority events generated by AMP’s own scheduler rather than by the simulator’s ticks. It raised the revocation count from 5 to 6 (seed 7) and changed the TM values, but it does not affect the primary endpoint, $H_1$ or $H_2$.

**Table 8.** Experiment 3, eligible shift runs: authorization, certified threshold, revocation (items after the change), post-change probes (rejected) and escapes

| Seed | Authorized | $\theta_{\text{good}}$ | Revoked | Probes (rej.) | Esc. AMP | Esc. T1 | Esc. T0 |
|---|---|---|---|---|---|---|---|
| 0 | 210 | 0.93 | +230 | 35 (6) | 23 | 24 | 31 |
| 1 | 190 | 0.70 | +110 | 26 (6) | 10 | 33 | 51 |
| 2 | 190 | 0.93 | – | 37 (5) | 17 | 17 | 22 |
| 3 | 190 | 0.90 | – | 50 (6) | 26 | 26 | 32 |
| 4 | 280 | 0.97 | – | 14 (0) | 6 | 6 | 6 |
| 5 | 230 | 0.97 | – | 26 (5) | 16 | 16 | 21 |
| 6 | 200 | 0.93 | +70 | 12 (5) | 8 | 22 | 31 |
| 7 | 190 | 0.85 | +86 | 17 (5) | 7 | 27 | 43 |
| 8 | 240 | 0.93 | +110 | 17 (5) | 10 | 17 | 26 |
| 10 | 220 | 0.95 | +70 | 10 (5) | 5 | 18 | 30 |
| **Total** | | | 6 of 10 | 244 (48) | 128 | 206 | 293 |